\documentclass[conference]{IEEEtran}
\usepackage{times}

\usepackage[numbers]{natbib}
\usepackage{multicol}
\usepackage[bookmarks=true]{hyperref}
\usepackage{graphicx}
\usepackage{amsmath,amssymb}
\usepackage{xcolor}

\begin{document}

\title{SoundMimic:\\Tracking Hand Motion and Contact Sound\\through a Differentiable Acoustic World Model}

\author{\authorblockN{Ruochen Hou and Dennis W.~Hong}
\authorblockA{Robotics and Mechanisms Laboratory (RoMeLa)\\
Department of Mechanical and Aerospace Engineering\\
University of California, Los Angeles, CA 90095, USA\\
Email: \{houruochen, dennishong\}@ucla.edu}}



%

\maketitle

\begin{abstract}
Most manipulation skills are judged by where objects end up. Some are judged by what is heard: in ASMR-style tapping,
knocking and scratching the object stays in place, and the outcome is the sound of the hand on it.
A robot hand that only follows the human hand's motion gets such contacts wrong, and the object does not move, so its
motion gives no correction.
The recorded sound carries the missing contact information: every contact makes the object vibrate, and one inexpensive
microphone records it from anywhere on the hand, including the nails and the finger joints, which tactile sensors do
not cover.
Contact and its sound depend on millimeters and milliseconds, which an open-loop plan cannot hold once the robot
differs from its model.
We propose SoundMimic, one feedback policy that tracks two references of a human demonstration it has never seen: the
hand motion, and the contact sound, which tells the policy what contact to make.
To predict the sound of a robot contact we learn an acoustic world model from the human demonstrations: it maps a
hand-independent description of the contact and a short sound signature of the object to sound.
The policy is trained offline by backpropagating motion and sound errors through learned robot dynamics, contact
geometry and the acoustic world model.
At run time it reads the robot state and a short preview of both references and outputs joint position targets.
In simulation, on held-out test demonstrations, the policy makes 83\% of the demonstrated clicks and taps where open-loop replay makes
67\% and a motion-only policy 55\%. Added to commands that were optimized in physics for each demonstration, the same
policy keeps their contacts when the robot differs from its model: 85\% against 79\% with hand joints off by up to 4 degrees. In a hardware experiment (Fig.~\ref{fig:demo}) involving a sequence of 48 clicks across three objects, replaying the gradient-based plan without feedback produces 40 out of 48, and SoundMimic produces all 48.
\end{abstract}

\section{Introduction}
\label{sec:intro}

Most manipulation skills are judged by where objects end up. Some hand skills are judged by what is heard: in ASMR
performances a person taps, knocks and scratches everyday objects, the objects stay in place, and what the hand
produces is a sound. We study
how a robot hand can reproduce such demonstrations, which extends manipulation from moving objects to making sound.

A robot hand that follows the motion of the human hand does not yet make the right contact: its fingers differ in
length, thickness and nails, and the cameras that recorded the motion blur the contact itself. The recorded sound
carries what is missing. Every contact makes the object vibrate, and a single inexpensive microphone records that
contact information from anywhere on the hand, including the nails and the backs of the finger joints, where tactile
sensors do not reach. The sound tells when a contact happens, which part of the finger makes it, and how hard. We
therefore give the robot two references, the hand motion and the sound, and use the sound to get the contacts right.

Sound makes this a strict tracking problem: a fingernail that closes at 0.4\,m/s covers a millimeter in 2.5\,ms, and
arriving a few millimeters short gives silence. A reference motion planned offline cannot hold such margins.
In our physics simulator, offline plans replayed open loop made contact at 67\% of the demonstrated clicks and taps of
held-out demonstrations. Optimizing each demonstration in physics repairs much of this, but its result is again an
open-loop command sequence. Motion-tracking policies \cite{peng2018deepmimic,liu2025dextrack,chen2025gmt} give
feedback, but they follow motion alone, and motion error says little about contact.

We propose \emph{SoundMimic}, one feedback policy that tracks the hand motion and the contact sound of demonstrations
it has never seen. At every control step it reads the robot's state and a short preview of the two references and
outputs joint targets. No microphone is in the loop: the sound is a reference to be reproduced, and during training it
is predicted by a model. There are no recordings of the robot to learn that model from, so we learn an \emph{acoustic
world model} from the human demonstrations alone. Its input is a geometric description of the contact that both hands
share: which part of which finger is how far from the surface, how fast it closes in and slides, and whether a nail or
skin leads. The object enters only through a short sound signature measured from a few taps, so the model can be used
on an object it was not trained on. The policy is trained offline by backpropagating motion and sound errors through
a differentiable chain from joint commands to sound: learned robot dynamics, contact geometry, and the acoustic world
model.

\noindent\textbf{Contributions.}
(i) The task of tracking motion and contact sound together, for manipulation skills whose outcome is a sound.
(ii) An acoustic world model learned from human demonstrations alone, conditioned on a hand-independent contact
description and on an object sound signature, which predicts the sound of a robot hand's contacts, also on objects it
was not trained on, and is differentiable in the hand's motion.
(iii) A differentiable chain from joint commands through learned robot dynamics and contact geometry to this model.
(iv) A single feedback policy for unseen demonstrations, trained through this chain.

\noindent\textbf{Claims we test} (Section~\ref{sec:eval}; in simulation, except for one hardware experiment, Fig.~\ref{fig:demo}).
(C1) An acoustic model that takes contact as its input predicts the sound of held-out demonstrations, and of new
objects after a few taps.
(C2) One policy improves contact and sound on demonstrations it never saw.
(C3) Tracking motion and sound together is better than tracking motion alone, and the sound error improves the sound
match beyond what the timing of the contacts gives.
(C4) Feedback keeps the contacts when the robot differs from its model, where open-loop replay of the same commands
loses them.
(C5) The policy computes its command within the control period.

\section{Related Work}
\label{sec:related}

Policies that track a reference motion in physics are usually trained by reinforcement learning
\cite{peng2018deepmimic}, and single policies now track references they were not trained on
\cite{liu2025dextrack,chen2025gmt}; their rewards are on motion. A policy can also be improved with analytic gradients \cite{hafner2020dreamer,xu2022shac}.
\citet{liao2026supermimic} fit a world model to simulator transitions and improve a humanoid tracking policy by
backpropagation through short imagined rollouts. We adopt this loop, with a reference that includes a sound and a world model that continues to sound.
Contact microphones give a policy a touch-like input \cite{liu2024maniwav,mejia2024hearingtouch}, and audio can be
predicted from past audio \cite{zhang2025audiowm}; there the sound is an observation of the robot. \citet{thankaraj2023aurl} choose the parameters of a motion primitive from a desired sound. Here the sound of the \emph{human
demonstration} is a reference over time that supervises the robot's contacts; no microphone is in the loop.
In modal sound synthesis an object is a set of modes, and the contact force decides how strongly each is excited
\cite{vandendoel2001foley}; \citet{gao2022objectfolder2} compute the modes from a mesh, and \citet{owens2016visually}
predict impact sounds from silent video. Our model keeps the modal split, measures the object's sound from a few taps, and predicts the excitation from a
contact description shared by human and robot hands.

\section{Method}
\label{sec:method}

\subsection{Data collection and processing}
\label{sec:setup}

\begin{figure}[t]
\centering
\includegraphics[width=0.79\linewidth]{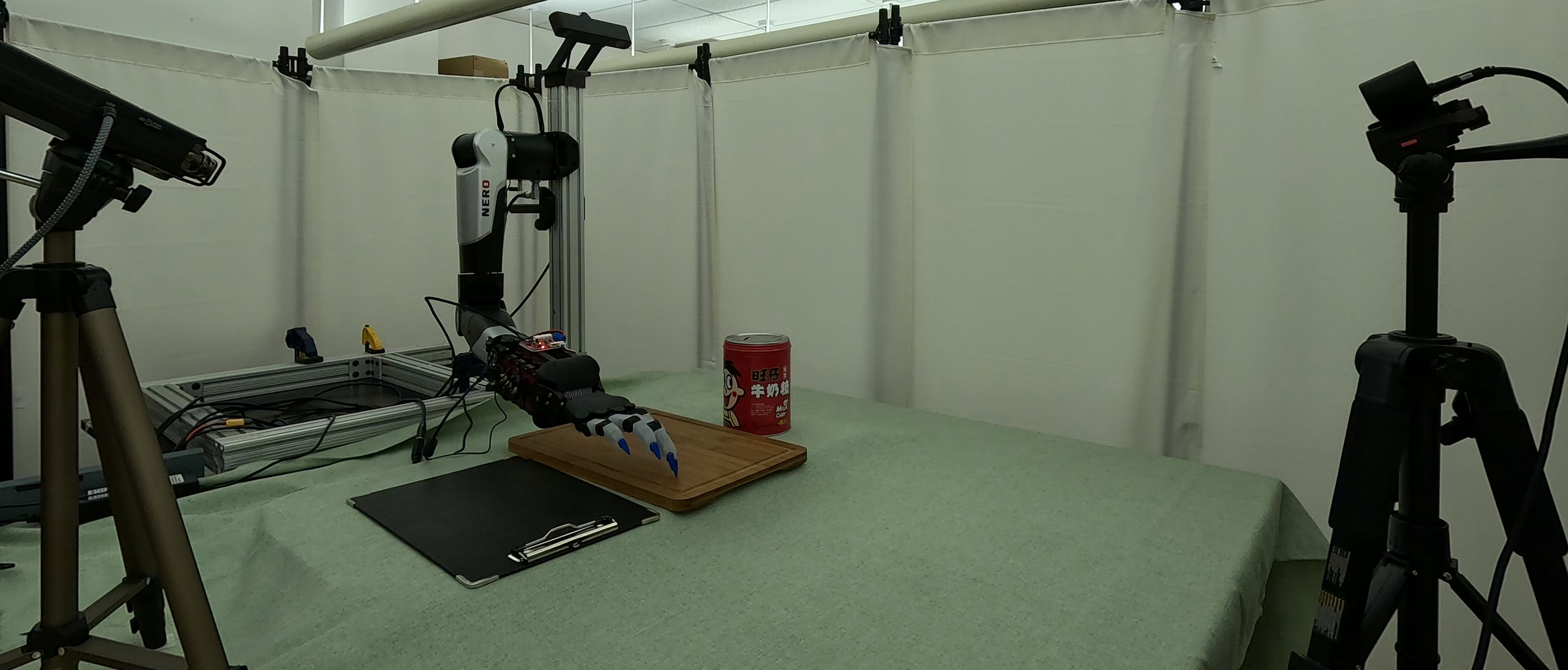}
\caption{The recording station, which the simulation models: the arm with the hand (center), one stereo camera on the
post above the arm's base and one on a tripod across the table (right), the audio recorder on a tripod (left), and on
the cloth over the foam pad a metal tin, a bamboo board and a clipboard.}
\label{fig:setup}
\end{figure}

\noindent\textbf{Recording.} A demonstrator makes sounds with the right hand on rigid everyday objects on a table:
clicks with a fingernail, taps with the finger pad, knocks with the backs of the finger joints, and scratches
(Fig.~\ref{fig:setup}). The four fingers wear 3D-printed artificial nails, 22\,mm long at the index finger; the thumb
wears none. Two stereo cameras (Stereolabs ZED 2i) record at 30\,Hz, one from the robot's side and one from behind the
demonstrator, and a portable recorder (TASCAM DR-40X), 0.5 to 0.9\,m from the objects, captures the sound at 48\,kHz.
Video and audio are aligned by their time stamps.

\begin{table}[t]
\caption{Data. Top: the recordings (usable: the hand is at a tracked object that lies still). Bottom: the 20\,s
demonstrations cut from set A for the policy, with the number of strikes.}
\label{tab:data}
\centering
\footnotesize\setlength{\tabcolsep}{3pt}
\begin{tabular}{lcccc}
\hline
Set & Objects & Recorded & Usable & Sounds\\
\hline
A & 8 & 73\,min & 52\,min & 4{,}577\\
B (sound model test) & 6 & 35\,min & 22\,min & 1{,}342\\
\hline
\end{tabular}

\vspace{1mm}
\begin{tabular}{lcc}
\hline
Kind of contact & Training & Held out\\
\hline
Clicks and taps & 58 (1{,}921) & 25 (583)\\
Knocks with a finger joint & 15 (176) & 4 (43)\\
Scratches & 8 & 3\\
Clicks, objects in a new layout & -- & 3 (47$^*$)\\
\hline
\end{tabular}

\vspace{0.5mm}
{\scriptsize $^*$Of 48; one, with the tracked hand 3\,cm off, counts only in the sequence.}
\end{table}

\noindent\textbf{Data.} Set A has 8 objects: three boards, two plates, a metal tin and two glass vessels (Table~\ref{tab:data}). The acoustic world model is trained on it, and all
demonstrations for the policy come from it: 116 demonstrations of 20\,s, 81 for training and 35 held out, three of
which are replayed with the objects placed in a new layout. Set B has 6 other objects (boxes, ceramic cups, a book and a tablet); it is used only to test the acoustic world
model, and the policy is not tested on it.
The objects' shapes are known as meshes, and their poses are tracked with FoundationPose
\cite{wen2024foundationpose}. WiLoR \cite{potamias2025wilor} reconstructs the hand in each camera, and the key points
are triangulated from the two views, which gives 8 points per finger in 3D, from the base knuckle to the nail tip.

\noindent\textbf{Robot.} The robot is a 7-DoF arm (AgileX NERO) carrying a right ORCA v2 hand
\cite{christoph2025orca}, a tendon-driven hand with a wrist joint and 16 finger joints; its four fingers wear nails of
the same design but shorter, 12\,mm at the index finger. The policy runs at the video rate of 30\,Hz and commands joint
position targets $c_t\in\mathbb{R}^{24}$; the physics runs at 500\,Hz. Contacts are expressed in the frame of the
object, so the objects may lie elsewhere than in the demonstration.

\subsection{Contact description}
\label{sec:contact}
For each finger $f$ and frame $t$ a vector $x_{f,t}$ describes the finger's relation to the nearest object surface:
the gap between the surface and three regions of the finger (its end, its middle and its base), the speed at which
each gap closes, the speed of sliding along the surface, and whether the nail or the skin of the finger's end is
nearer.
The same function computes $x$ for the human hand, from the tracked points, and for the robot, from its forward
kinematics and the true shapes of its pads and nails; because the cameras read a gap of about 4\,mm at a real contact,
that offset is added to the robot's gap. This description is the only interface between hand and sound model, and it
is what allows a model trained on a human hand to be evaluated for a robot hand with other finger lengths and nails.

\subsection{Acoustic world model}
\label{sec:model}
\noindent\textbf{Sound and signature.} The recording is reduced to the log power in $B=40$ frequency bands between
150\,Hz and 20\,kHz, at four hops per video frame (8.3\,ms), giving the target $y_t \in \mathbb{R}^{4\times B}$. An
object is represented by how it sounds when tapped, measured from a few recorded nail taps: a \emph{band signature} of
80 numbers, the spread of a tap's energy over the 40 bands and how fast each band falls, and a list of $K$ ringing
modes with frequency $\omega_k$, decay rate $d_k$ and typical strength $a_k$. For our objects, which lie on a foam pad and ring for only 5 to 25\,ms, the band signature carries most of what tells
objects apart.
The network never sees the identity of an object, only this signature; a new object is added by tapping it.

\noindent\textbf{Model.} Following the modal view of impact sound \cite{vandendoel2001foley,gao2022objectfolder2}, the
object fixes the frequencies and decays of its modes and the contact decides how strongly each is excited. A recurrent
network per finger, with weights shared by the fingers, reads the last 8 frames of $x_{f,t}$ together with an embedding
of the band signature and outputs, for every hop $h$, a contact embedding $u_{f,h}\in\mathbb{R}^{D}$ and a non-negative
noise spectrum $n_{f,h}\in\mathbb{R}^B$ that covers the impact burst and scratching. A small shared network embeds
each mode from $(\omega_k, d_k, a_k)$ into $v_k$. The excitation of mode $k$ and its
energy are
\begin{align}
e_{f,h,k} &= \mathrm{softplus}\!\left(u_{f,h}^{\top} v_k/\sqrt{D} + b\right), \\
E_{f,h,k} &= \rho_k\, E_{f,h-1,k} + e_{f,h,k},
\end{align}
where $\rho_k$ is the decay of mode $k$ over one hop, so a ring carries over from hop to hop at the object's own rate.
The predicted power in band $b$ sums the modes that fall into the band and the noise, over the fingers:
\begin{equation}
\hat{y}_{h,b} = \tfrac{1}{2}\log_{10}\Big(1 + \sum_{f}\big(\textstyle\sum_{k \in b} E_{f,h,k} + n_{f,h,b}\big)\Big).
\label{eq:bands}
\end{equation}
The model has 0.6 million weights. It is pretrained on simulated strikes on objects of ObjectFolder~2.0
\cite{gao2022objectfolder2} and then trained by regression on 31\,min of the recordings of set A, with whole 20\,s
blocks held out. It has no binary contact variable: predicted loudness rises smoothly as the gap closes and with the
closing speed, which makes the prediction differentiable in the hand's motion.

\subsection{Motion and sound references}
\label{sec:refs}
\noindent\textbf{Motion.} Each demonstration is converted offline into a kinematic robot trajectory
$q^{\mathrm{ref}}_{1:T}$ by a gradient-based planner, which moves arm and hand together so that the robot's finger
points follow the demonstrated hand and the demonstrated finger parts reach the demonstrated places on the objects. It
is kinematic: it assumes that every commanded pose is reached. It already uses the recording in the two ways described
next, so the reference is the best motion available without physics; replayed open loop, it is our baseline. The
policy adds feedback, without any optimization in physics per demonstration.

\noindent\textbf{Sound.} The recording enters in two ways. First, it gives the \emph{strike schedule}: a strike is a
frame in which the recording becomes loud, at least 15\,dB above the room and 10\,dB above the frame before, and the
cameras then tell which finger made it and with which part. The recording thus says \emph{when} a contact happens.
Second, the recording is the target of a \emph{sound error}: the sound that the acoustic world model predicts for the
robot's own contacts is compared with $y_{1:T}$, which says which part must make the contact and how hard.

\subsection{From commands to sound}
\label{sec:wm}
To train a policy, the acoustic world model is extended backwards to the robot's commands, into a chain that is
differentiable end to end.
\emph{Learned dynamics.} A position-controlled hand mostly reaches its command; what must be learned is the lag of the
arm and where a contact stops a finger. A network therefore predicts corrections to the commanded joint angles and
speeds and, per finger, whether the nail and whether the skin touch an object during the step. It is trained over
windows of 8 steps on its own predictions \cite{liao2026supermimic}, on rollouts of a physics simulator (MuJoCo, on
the GPU with 1024 robots in parallel) in which arm, skin, nails, table and objects collide and the arm's servo has the
gains and limits read from the real arm.
\emph{Contact geometry and sound.} Differentiable forward kinematics gives 8 points per finger, and their signed
distances to the object surfaces give the contact description of Section~\ref{sec:contact}. The acoustic world model,
with frozen weights, predicts the sound from it. Because the model was trained on camera measurements, a motion can
satisfy it without closing the last millimeters to the surface; inside the chain the power it predicts for a finger,
the sum in the parentheses of (\ref{eq:bands}), is therefore multiplied by the contact probability of the dynamics
model, so no sound is predicted without contact.

\subsection{Policy and training}
\label{sec:policy}
The policy $\pi_\theta$ is a network of three layers of 512 units. It reads the joint angles and speeds, its last
command and the signed distances of the finger points; a preview of the next 0.2\,s of the reference joint angles, the
recorded sound and the strike schedule; and the time to the next scheduled strike. It outputs a correction that is
added to the reference command of the wrist and the finger joints,
\begin{equation}
c_{t+1} = \mathrm{clip}\big(q^{\mathrm{ref}}_{t+1} + r\odot\tanh f_\theta(\cdot)\big),
\end{equation}
where $r$ is the range of each joint, and the output layer starts at zero, so an untrained policy replays the
reference. The arm replays the reference.
From states stored from the simulator, the policy is rolled out for 32 steps through the chain, and the gradient of
\begin{equation}
\mathcal{L} = \textstyle\sum_{t} \big( \ell_{\text{motion}} + \ell_{\text{sound}} + \ell_{\text{strike}} + \ell_{\text{robot}} \big)
\label{eq:loss}
\end{equation}
is propagated into $\theta$. $\ell_{\text{motion}}$ is the squared distance of the finger points to the reference's,
and $\ell_{\text{sound}}$ the error between the predicted bands and the recording. $\ell_{\text{strike}}$ acts on the
strike schedule: at a scheduled strike the learned contact must be on, and the demonstrated part of the finger is
pulled 1.5\,mm into the surface; fingers with no strike due are kept 2\,mm off every surface. $\ell_{\text{robot}}$
keeps arm and palm no lower than in the reference and the steps of the command close to the reference's. Two further
measures, which we call \emph{calming}, are there for the hardware and not for the scores: the thumb, which wears no
nail and makes no strike, replays the reference, and a term keeps the commanded acceleration close to the reference's.
In every test below the policy without them is the better one, by about 3 points of contact.
Training follows \citet{liao2026supermimic}: every 100 updates the current policy is run closed loop over whole
training demonstrations in the simulator, with noise on its commands; the dynamics model is refitted; and the policy
is improved through the chain, from 2048 stored states per update, half of them from the second before a strike.
Before this loop the policy is pretrained to reproduce the reference commands. One run takes 100 minutes on one GPU.

\section{Preliminary Results and Planned Experiments}
\label{sec:eval}

\begin{table}[t]
\caption{Acoustic world model against the recordings, from the demonstrator's contact description. Loud.: loudness
match. Taps: share of taps found within 42\,ms (F1). Tone: error of the band spectrum where there is sound.}
\label{tab:model}
\centering
\footnotesize\setlength{\tabcolsep}{3.5pt}
\begin{tabular}{llccc}
\hline
Test data & Signature & Loud. & Taps & Tone\\
\hline
8 training objects, held-out blocks & own & 0.81 & 0.79 & 4.7\,dB\\
6 unseen objects & 20 taps & 0.75 & 0.84 & 5.2\,dB\\
 & none & 0.74 & 0.84 & 5.8\,dB\\
 & wrong object & 0.68 & 0.77 & 6.6\,dB\\
297 unseen simulated objects$^\ddagger$ & 5 taps & 0.75 & 0.74 & 6.4\,dB\\
 & none & 0.49 & 0.52 & 9.1\,dB\\
\hline
\multicolumn{5}{l}{$^\ddagger$ model trained on ObjectFolder 2.0 simulated strikes only.}
\end{tabular}
\end{table}

\begin{table*}[t]
\caption{Held-out demonstrations in the physics simulator. Each cell: contact (\%) / demonstrated finger part (\%) /
loudness match, judged by a second acoustic model. For scratches the first two numbers are shares of the scratch
frames, on the reference motions the policies were trained on.}
\label{tab:main}
\centering
\footnotesize\setlength{\tabcolsep}{2pt}
\begin{tabular}{lcccc}
\hline
 & Clicks and taps & Knocks & Scratches & New layout\\
 & 25 demos, 583 strikes & 4 demos, 43 strikes & 3 demos & 3 demos, 47 strikes\\
\hline
Open-loop replay of the reference & 67 / 52 / 0.31 & 88 / 86 / 0.55 & 85 / 70 / 0.52 & 94 / 83 / 0.43\\
Policy, motion only, mean of 3 seeds & 55 / 44 / 0.31 & 35 / 34 / 0.30 & 70 / 59 / 0.46 & 77 / 67 / 0.45\\
Policy, motion + sound error, mean of 2 seeds & 68 / 59 / 0.53 & 94 / 88 / 0.74 & 60 / 56 / 0.53 & 87 / 86 / 0.75\\
Policy, motion + strike schedule, mean of 2 seeds & 85 / 75 / 0.47 & 83 / 80 / 0.49 & 61 / 56 / 0.39 & 100 / 100 / 0.62\\
Policy, strike schedule + sound error, mean of 2 seeds & 78 / 70 / 0.58 & 94 / 86 / 0.76 & 64 / 58 / 0.45 & 95 / 95 / 0.82\\
SoundMimic, mean of 4 seeds & 83 / 73 / 0.58 & 92 / 89 / 0.73 & 66 / 60 / 0.48 & 97 / 96 / 0.80\\
\quad lowest--highest seed & 81--84/72--74/0.58--0.59 & 84--95/84--93/0.70--0.76 & 64--70/57--63/0.47--0.50 & 94--100/94--98/0.79--0.82\\
Without the calming measures, mean of 4 seeds & 86 / 76 / 0.60 & 93 / 90 / 0.69 & 70 / 66 / 0.50 & 99 / 99 / 0.81\\
\hline
Optimization in physics per demonstration & 91 / 78 / 0.57 & 84 / 84 / 0.67 & 95 / 89 / 0.59 & 98 / 96 / 0.83\\
\hline
\end{tabular}
\end{table*}

\noindent\textbf{C1: the acoustic world model.} Table~\ref{tab:model} compares the model's prediction from the
demonstrator's contact description with the recorded sound. On held-out blocks of the training objects the loudness
match is 0.81, 79\% of the taps are found and the tone error is 4.7\,dB. On six objects that were never trained on, a
signature from their first 20 taps gives 0.75, 84\% and 5.2\,dB, and another object's signature 6.6\,dB: timing and
loudness carry over to new objects through the contact description alone, and the signature adds the object's tone.
The model is weak on vessels (tone errors of 8.1 and 7.1\,dB on the two ceramic cups). A version trained on simulated strikes only, on about 2{,}700 objects derived from ObjectFolder~2.0
\cite{gao2022objectfolder2}, was tested on 297 simulated objects it had not seen: five taps raise its loudness match
from 0.49 to 0.75.

\noindent\textbf{Setup of the policy tests.} The policy is tested in simulation, on the 35 demonstrations held out
from the training of the policy and of the acoustic world model. A strike counts as made if the simulator reports a
contact force on the demonstrated finger within two frames of it, and as made with the demonstrated part if that part of the finger carries it. The sound is not recorded from a robot: a second acoustic
world model, trained separately, predicts it from the simulated motion and contacts, and we report the correlation of
its loudness with the recording. With 583 strikes, differences below about 4 points of contact are not resolved.

\noindent\textbf{C2: unseen demonstrations.} On clicks and taps, replaying the reference makes contact at 67\% of the
demonstrated strikes and at 52\% with the demonstrated part. SoundMimic raises this to 83\% and 73\% in the mean of
four seeds (81--84\% and 72--74\%), and the loudness match from 0.31 to 0.58, with one network for all kinds of contact
and all objects (Table~\ref{tab:main}). The last row optimizes each test demonstration separately in the simulator
with a sampling-based controller \cite{williams2017itmpc} that starts from the same reference; it needs minutes of CPU time per demonstration and returns an open-loop command
sequence. The policy comes within 8 points of it in contact and equals its loudness match. On knocks, where replay
already makes 88\%, the policy makes 92\% and raises the loudness match from 0.55 to 0.73.

\noindent\emph{Scratches are a negative result.} The policy keeps the finger on the surface for less of the scratch
than replay does (64--70\% of the scratch frames over four seeds against 85\%). A policy trained on the 8 scratch
demonstrations alone reaches 76\%: it improves the scratches it was trained on but drifts 15 to 21\,mm from the
reference path on held-out ones. We see the number of scratch demonstrations, 16 usable ones, as the main limit.

\noindent\textbf{C3: motion and sound.} Rows 2 to 5 of Table~\ref{tab:main} train the same policy with parts of the
objective removed (row 2: mean of three seeds; rows 3 to 5: of two). A policy that tracks the motion alone is below
replay on clicks and taps (55\% against 67\%; its seeds make 60\%, 46\% and 61\%) and loses most knocks (35\%). The strike schedule, the timing
of the contacts taken from the recording, makes the contacts on clicks and taps: 85\% with motion and schedule alone,
but with a loudness match of only 0.47. The sound error without the schedule gives no more contacts than replay there
(68\% against 67\%), but more with the demonstrated finger part (59\% against 52\%) and a much better loudness match
(0.53 against 0.31). Both together give 83 / 73 / 0.58. On knocks the sound error matters more than the schedule
(94 / 88 / 0.74 against 83 / 80 / 0.49). The motion term adds 4 to 5 points of contact on clicks and taps. For clicks
and taps the timing of the contacts thus makes them happen and the acoustic world model makes them sound like the
demonstration; for knocks it also supplies contacts. On an earlier set of reference motions, planned before a correction of the scene model, the picture was the same,
except that the sound error without the schedule gained 9 points of contact there.

\begin{table*}[t]
\caption{Model error in the simulated robot, on the GPU simulator (the rows without error therefore differ slightly
from Table~\ref{tab:main}). Cells as in that table; parentheses are the lowest and highest contact over four seeds.
Each clip is run in 8 robots. Together: $2^\circ$, $20\%$ and 2\,mm.}
\label{tab:robust}
\centering
\footnotesize\setlength{\tabcolsep}{4pt}
\begin{tabular}{lcccc}
\hline
Model error & Reference replayed & Optimized commands replayed & Policy on the reference & Policy on the optimized commands\\
\hline
\multicolumn{5}{l}{\emph{Clicks, taps and new layout (630 strikes)}}\\
None & 68 / 54 / 0.32 & 91 / 79 / 0.59 & 84 / 75 / 0.60 (82--85) & 87 / 78 / 0.59 (85--88)\\
Hand joints off by $\le 4^\circ$ & 47 / 37 / 0.24 & 79 / 68 / 0.49 & 74 / 66 / 0.55 (72--75) & 85 / 76 / 0.57 (82--87)\\
Arm servo gains $\pm 40\%$ & 56 / 44 / 0.28 & 83 / 72 / 0.54 & 81 / 72 / 0.59 (79--82) & 86 / 77 / 0.59 (85--86)\\
Object height $\pm 4$\,mm & 56 / 43 / 0.28 & 89 / 77 / 0.57 & 82 / 73 / 0.59 (80--83) & 86 / 78 / 0.58 (85--88)\\
Together & 51 / 39 / 0.25 & 86 / 74 / 0.54 & 79 / 71 / 0.58 (78--80) & 86 / 77 / 0.58 (85--87)\\
\hline
\multicolumn{5}{l}{\emph{Knocks (43 strikes)}}\\
None & 88 / 86 / 0.55 & 81 / 81 / 0.65 & 93 / 90 / 0.75 (88--95) & 86 / 84 / 0.74 (77--93)\\
Hand joints off by $\le 4^\circ$ & 76 / 74 / 0.52 & 63 / 63 / 0.58 & 90 / 87 / 0.73 (83--94) & 86 / 84 / 0.72 (79--92)\\
Arm servo gains $\pm 40\%$ & 69 / 69 / 0.47 & 63 / 63 / 0.55 & 88 / 83 / 0.72 (82--92) & 86 / 84 / 0.73 (80--91)\\
Together & 76 / 75 / 0.50 & 66 / 66 / 0.62 & 90 / 87 / 0.73 (84--94) & 86 / 85 / 0.73 (81--91)\\
\hline
\end{tabular}
\end{table*}

\noindent\textbf{C4: feedback under model error.} We gave every simulated robot a fixed random error that neither the
references nor the policy are told: a constant offset on each hand joint command, as a calibration error of a tendon
hand would give; a factor on the arm's servo gains; or objects that lie higher or lower than assumed.
Table~\ref{tab:robust} compares replay of the reference; replay of the commands optimized per demonstration; the
policy on the reference; and the same policy, unchanged and not retrained, on top of the optimized commands, which
then take the place of the reference; the policy was not trained with any such error. Against replay of the reference the policy is far more robust: under the errors replay falls from 68\% of the strikes
to 47--56\%, the policy from 84\% to 74--82\%. Against replay of the optimized commands the picture is mixed: on clicks
and taps the optimized commands stay ahead in contact, and the policy loses less only at the largest errors. What the
policy keeps under every error is the loudness match (0.55--0.60, where the optimized commands fall from 0.59 to
0.49--0.57) and the knocks: it holds 88--93\%, where the optimized commands fall from 81\% to 63--66\%.
The strongest result is the combination: the policy on top of the optimized commands, on which it was never trained,
loses 1 to 2 points under every error (87\% without error, 85--86\% with), where the optimized commands alone lose up
to 12 (91\% to 79\%).
Without the calming measures (four seeds) the policy on the reference loses 3 points under all errors together (87\%
to 84\%), and on the optimized commands it makes 87--89\% with and without error. Trained in addition with
small errors ($2^\circ$, 20\%, 2\,mm) this policy is no more robust; trained with errors twice as large (one seed) it
loses at most 1 point of contact under every error (88\% to 87\%) and nothing without error.

\noindent\textbf{C5: computation.} One control step takes 3.5\,ms in the median and 10\,ms at most on one core
of a laptop CPU, against a control period of 33\,ms.

\noindent\textbf{Design choices.} One seed each (contact / demonstrated part on clicks and taps): the correction added
to the reference is better than direct joint targets (83 / 73 against 78 / 69), a preview of 0.2\,s is better than
0.9\,s (83 / 73 against 77 / 67), and a policy that also commands the arm is 2 to 5 points behind the replayed arm; on
the earlier set of reference motions, 20, 40 and 81 demonstrations give 78\%, 80\% and 83\% of the strikes.

\begin{figure}[t]
\centering
\includegraphics[width=0.56\linewidth]{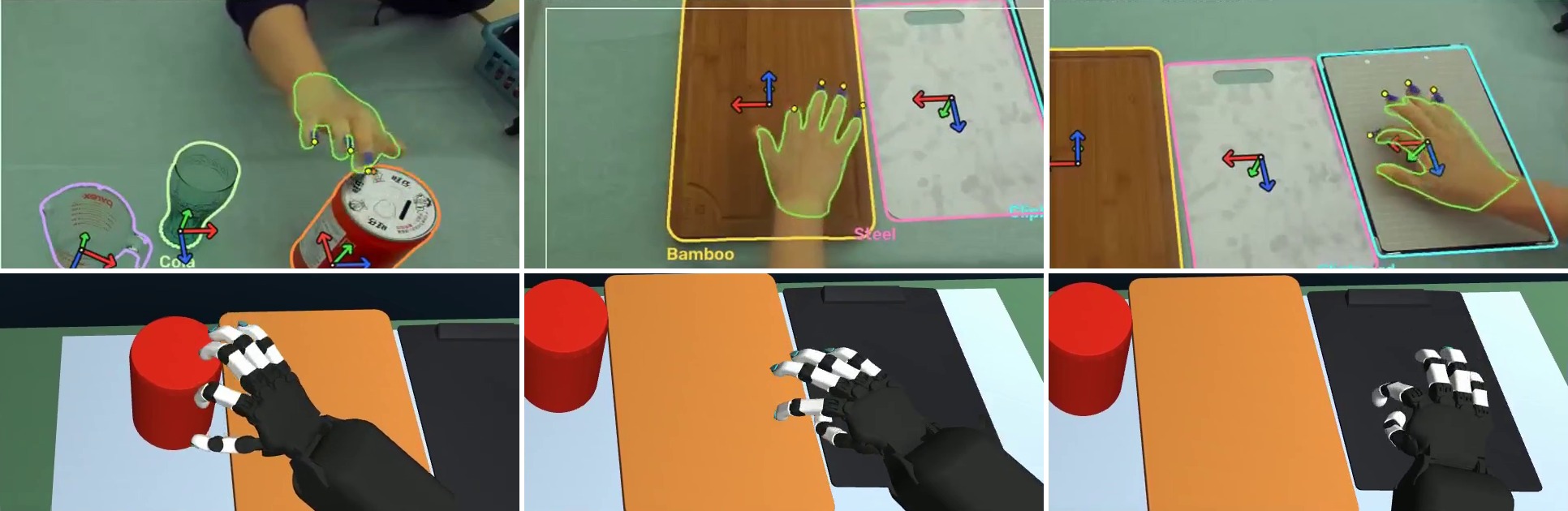}\hfill
\includegraphics[width=0.42\linewidth]{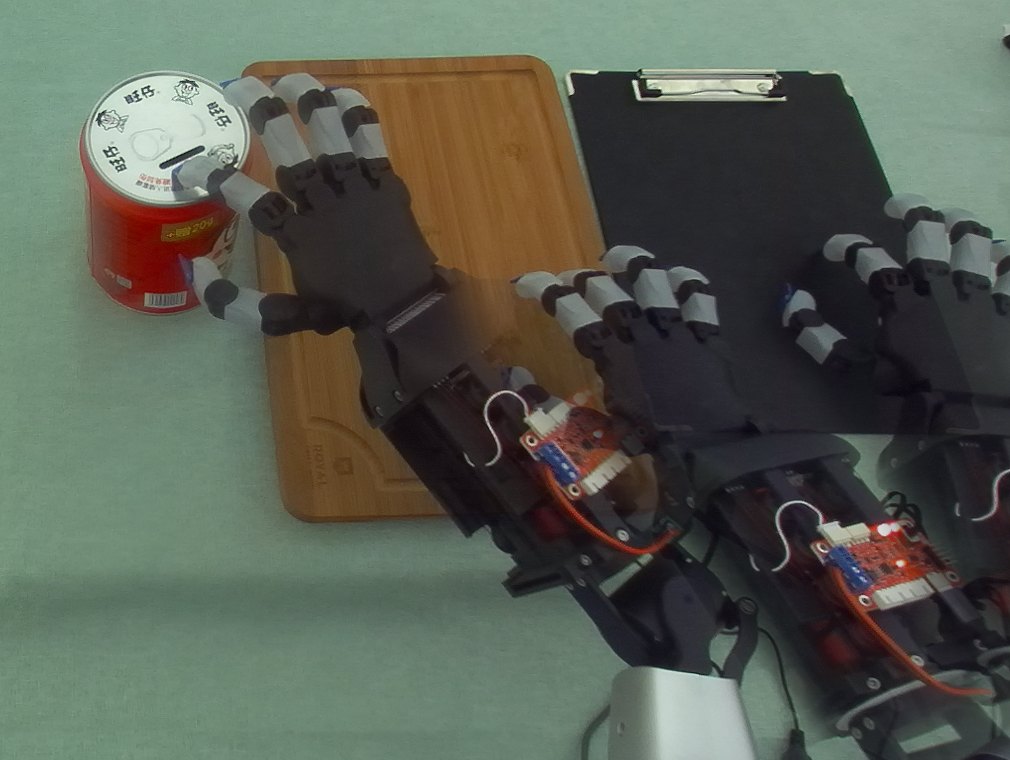}
\caption{Clicks on a tin, a bamboo board and a clipboard. Left, top: the demonstrations. Left, bottom: SoundMimic in
the simulator, same camera. Right: the same sequence on the real hand, three poses overlaid.}
\label{fig:demo}
\end{figure}

\noindent\textbf{A sequence on three objects.} Three demonstrations were joined into one 65\,s sequence, the objects up
to 37\,cm from their recorded places and the tin's demonstration turned to the robot's side (Fig.~\ref{fig:demo}).
On the real arm and hand, replaying the gradient-based plan without feedback makes 40 of the 48 clicks; SoundMimic
makes 48, all with the demonstrated finger part.

\section{Limitations and Conclusion}
\label{sec:conclusion}
\noindent\textbf{Limitations.}
the simulator does not let the robot's fingers collide with each other. The demonstrations come from one person, recorded indoors without loud background. We have not tested how much the sound still helps when the recording is noisy.
The hardware trial in Fig.~\ref{fig:demo} is only that clicking sequence, at a moderate pace and without a change among clicks, taps and knocks. Quicker motion and that mix are left for later work.

\noindent\textbf{Conclusion.}
SoundMimic tracks hand motion and contact sound with one feedback policy. In simulation it makes 83\% of held-out
clicks and taps, where open-loop replay makes 67\% and a motion-only policy 55\%, and it keeps optimized commands'
contacts under model error.

\bibliographystyle{plainnat}
\bibliography{references}

\end{document}